\pdfoutput=1

\documentclass{article}

\usepackage{microtype}
\usepackage{graphicx}
\usepackage{subcaption}
\usepackage{booktabs} 
\usepackage{multirow}
\usepackage{colortbl}

\usepackage{hyperref}

\usepackage[preprint]{icml2027}

\usepackage{amsmath}
\usepackage{amssymb}
\usepackage{mathtools}
\usepackage{amsthm}

\usepackage[capitalize,noabbrev]{cleveref}

\definecolor{tabcol}{HTML}{F4F5F6}
\definecolor{tabours}{HTML}{E1EFF9}
\definecolor{taboursbase}{HTML}{F1F6FC}

\theoremstyle{plain}
\newtheorem{theorem}{Theorem}[section]
\newtheorem{proposition}[theorem]{Proposition}

\theoremstyle{definition}

\theoremstyle{remark}

\makeatletter
\renewcommand{\printAffiliationsAndNotice}[1]{\global\icml@noticeprintedtrue%
  {\let\thefootnote\relax\footnotetext{\raggedright\hspace*{-1.8em}\ificmlshowauthors #1\fi%
    \ifdefined\ispreprint\else\\[2pt]\Notice@String\fi}}
}

\ifdefined\icml@noticeprintedtrue
  \newcommand{\PFauthor}[3]{\icmlauthor{#1}{#2}}
  \newcommand{\PFauthorNotes}[1]{\printAffiliationsAndNotice{#1}}
\else
  \newcommand{\PFauthor}[3]{\icmlauthor{#1\textsuperscript{#3}}{#2}}
  \newcommand{\PFauthorNotes}[1]{%
    \par\noindent{\footnotesize
    \textsuperscript{*}Yuhao Wei and Ze Xu contributed equally. \quad
    \textsuperscript{\dag}Jie Li and Gang He are the corresponding authors.}\par}
\fi
\makeatother

\icmltitlerunning{PolarFlow: World-Guided Reinforcement Learning via Attraction and Repulsion for One-Step Driving Policies}

\begin{document}

\twocolumn[
  \icmltitle{PolarFlow: World-Guided Reinforcement Learning\texorpdfstring{\\}{ }via Attraction and Repulsion for One-Step Driving Policies}

  \icmlsetsymbol{equal}{*}
  \icmlsetsymbol{corr}{\dag}
  \icmlsetsymbol{cqu}{1}
  \icmlsetsymbol{thu}{2}
  \icmlsetsymbol{changan}{3}
  \icmlsetsymbol{geely}{4}

  \kern -0.22in
  \begin{icmlauthorlist}
    \PFauthor{Yuhao Wei}{cqu,equal}{1,*}
    \PFauthor{Ze Xu}{cqu,equal}{1,*}
    \PFauthor{Delin Ouyang}{cqu}{1}
    \PFauthor{Chen Yang}{cqu}{1}
    \PFauthor{Rende Cheng}{cqu}{1} \\
    \PFauthor{Yingchen Wang}{cqu}{1}
    \PFauthor{Jie Li}{cqu,corr}{1,\dag}
    \PFauthor{Gang He}{thu,changan,corr}{2,3,\dag}
    \PFauthor{Zhanhua Zhang}{geely}{4}
    \PFauthor{Guofa Li}{cqu}{1}
  \end{icmlauthorlist}
  
  \vskip 0.1in
  
  {\centering\footnotesize
    \textsuperscript{1}College of Mechanical and Vehicle Engineering, Chongqing University \quad
    \textsuperscript{2}School of Vehicle and Mobility, Tsinghua University \\
    \textsuperscript{3}Chongqing Changan Automobile Co., Ltd. \quad
    \textsuperscript{4}Geely Automobile Research Institute (Ningbo) Co., Ltd.\par}
  
  \icmlkeywords{Autonomous Driving, World-Action Models, Flow Matching, Reinforcement Learning, Motion Planning}
  
  \vskip 0.1in
]

\PFauthorNotes{\textsuperscript{*}Equal contribution. \textsuperscript{\dag}Corresponding authors.}

\begin{abstract}
World-action models (WAMs) leverage scenario prediction to provide flow-matching action experts with rich spatiotemporal priors for end-to-end autonomous driving. However, existing WAMs entangle scene conditioning and policy exploration with action-level noise and stochastic transitions, yielding redundant, noise-sensitive world features and limited, inefficient exploration for one-step planners. We train \textbf{PolarFlow}, a one-step planner, with world-guided RL that combines attraction and repulsion in control space. It aggregates multi-view dynamics into compact scene registers and injects these world representations into action generation via asymmetric joint attention and adaptive layer normalization. During training, ExploreNet queries the same registers to guide joint sampling of longitudinal acceleration and yaw rate sequences, generating a group of candidate trajectories per scene for RL. One-step reinforcement flow distillation maps signed advantages derived from intra-group reward differences to a single velocity target. This target jointly updates the world model and planner, steering the policy toward higher-reward maneuvers and away from lower-reward ones. Trained solely on NAVSIM, PolarFlow generates a single trajectory in one step, scoring 93.76 PDMS and 93.00 EPDMS on \texttt{navtest}. It also sets the state of the art in zero-shot planning on nuScenes and in closed-loop driving on HUGSIM and WorldEngine. Code is available at \url{https://github.com/wyh-autonomy/PolarFlow}.
\end{abstract}

\section{Introduction}
\label{sec:intro}

\begin{figure}[!t]
  \centering
  \includegraphics[width=\columnwidth]{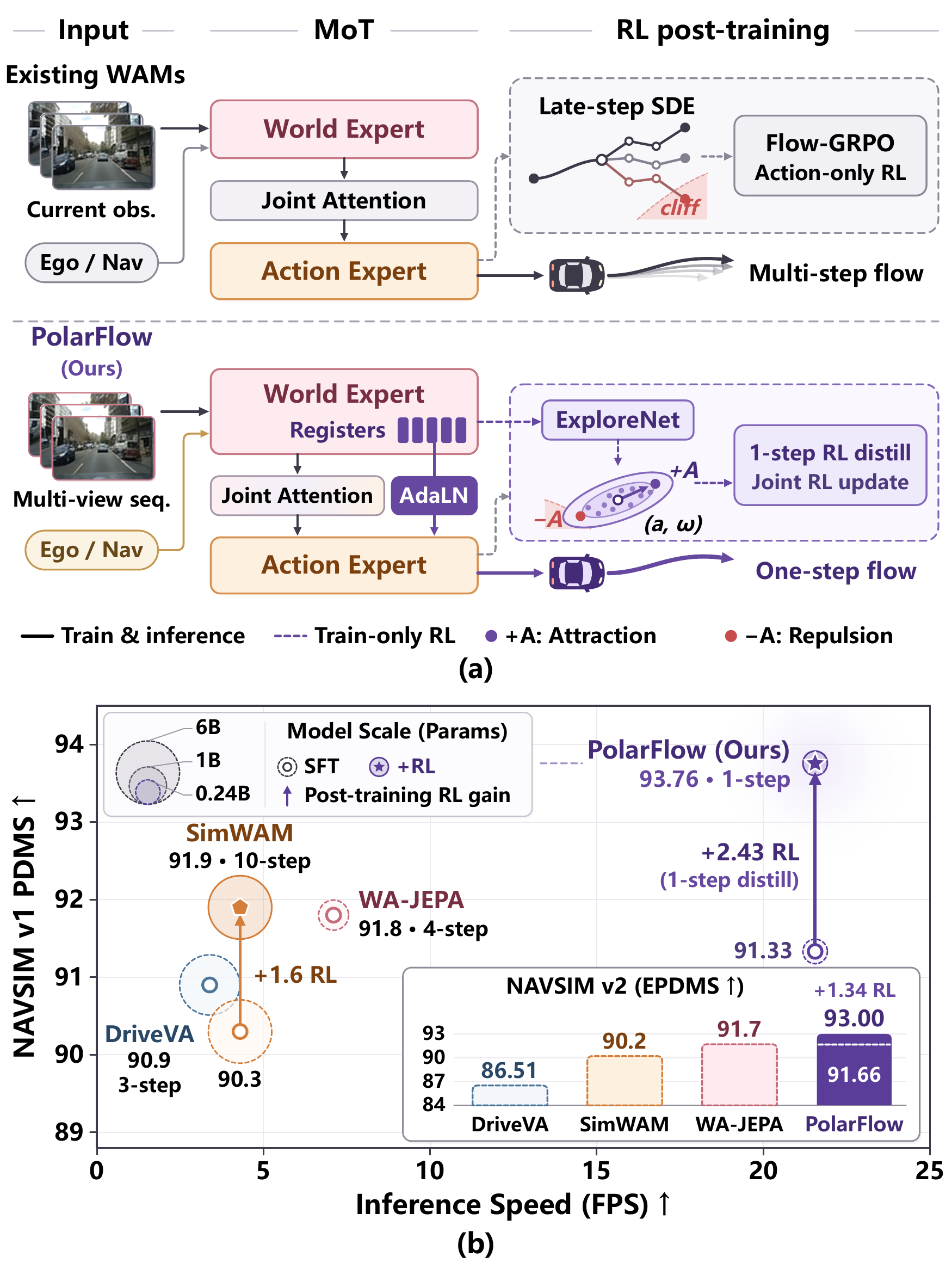}
  \caption{\textbf{PolarFlow paradigm and performance.} \textbf{(a)} Shared scene registers guide action generation and exploration. \textbf{(b)} RL raises NAVSIM PDMS by 2.43 points in one step. Online FPS is measured on a single NVIDIA RTX PRO 6000 GPU.}
  \label{fig:paradigm}
\end{figure}

End-to-end autonomous driving learns ego motion planning policies directly from sensor observations \cite{hu2023uniad,jiang2023vad,weng2024paradrive}. To enrich spatiotemporal representations for planning, recent methods introduce world models that capture traffic dynamics through future scene prediction. One line, such as DriveVA and DriveWAM \cite{liu2026driveva,shi2026drivewam}, uses pretrained video generators to forecast future frames, whereas another, exemplified by WA-JEPA \cite{wang2026wajepa}, predicts future representations directly in vision foundation model (VFM) feature space \cite{assran2025vjepa2}. Building on this foundation, world-action models (WAMs) couple future prediction with action generation, conditioning an action expert on these spatiotemporal representations for generative modeling of continuous ego trajectories. Within this setting, flow matching \cite{lipman2023flow} has become a prevailing paradigm for the action expert, learning a conditional velocity field that transports initial noise to the continuous trajectory distribution. In Mixture-of-Transformers (MoT) architectures \cite{liang2025mot} such as DriveMoT \cite{liu2026drivemot}, the action expert reads dense visual features from the world expert via layer-wise joint attention to predict the flow velocity.

Such dense world representations preserve fine-grained road geometry and local motion cues \cite{lu2026geowam,murlabadia2026vjepa21}, helping the action expert align ego actions with local scene structure. However, relying solely on joint attention impedes efficient learning. First, decision-critical dynamics are dispersed across multi-view visual tokens \cite{li2025law} and historical frames, and remain tightly entangled with extensive static background. Second, a flow-matching action expert reads world features through queries constructed from noisy actions \cite{peebles2023dit}, so the queries fluctuate across flow timesteps and noise draws even for a fixed scene. Without a compact, noise-invariant scene-level representation, the action expert must repeatedly filter and aggregate global context from numerous redundant visual tokens \cite{kirby2026drivor} while regressing a continuous velocity field, compounding its learning burden and undermining consistent scene understanding across the trajectory.

Beyond representation interaction, the training paradigm also constrains planning. Pure imitation risks mode collapse \cite{bansal2019chauffeurnet,codevilla2019limitations}, and while reinforcement learning (RL) post-training transcends demonstrations via multi-candidate comparison, applying it to flow matching exposes a tension among exploration, optimization, and efficiency. Deterministic ordinary differential equation (ODE) sampling lacks both exploration stochasticity and direct transition densities. Flow-GRPO \cite{liu2025flowgrpo} couples exploration to likelihood-ratio updates via stochastic differential equation (SDE) steps, raising sampling costs. SimWAM \cite{zhao2026simwam} applies Flow-GRPO with a frozen world model, so rewards cannot shape scene representations. In real-time one-step flows \cite{xing2025goalflow,wang2026meanfuser}, this conflict sharpens. Removing intermediate states leaves only initial noise, which imitation tends to fold into nearly identical trajectories, while fixed, scene-agnostic perturbations ignore traffic context and waste samples on maneuvers with indistinguishable rewards. This raises two questions. First, how can we condense dense world dynamics into a compact scene representation guiding action generation and adaptive exploration? Second, how can we decouple exploration from one-step generation to jointly update the world and action experts from reward and action differences without likelihood ratios?

To this end, we introduce \textbf{PolarFlow}, a one-step WAM illustrated in \cref{fig:paradigm}a that uses the world model to guide both action generation and policy exploration. PolarFlow learns scene dynamics through multi-view future feature prediction and aggregates decision-relevant cues into compact scene registers. The Action Expert reads layer-wise World Expert features via asymmetric joint attention while conditioning on the global register representation to predict sequences of longitudinal acceleration and yaw rate $(a, \omega)$ in a single step. During RL post-training, ExploreNet queries these same registers with ego motion history and the navigation command to sample scene-appropriate $(a, \omega)$ variations, and \textbf{one-step reinforcement flow distillation} translates intra-group reward differences into a single velocity target that jointly updates both experts. At inference, PolarFlow requires neither ExploreNet nor an external trajectory scorer. As shown in \cref{fig:paradigm}b, it generates a single driving trajectory in one step with high planning accuracy and low latency. Our main contributions are as follows: 

\begingroup
\setlength{\parskip}{0pt}
\begin{list}{\labelitemi}{
  \setlength{\leftmargin}{1em}
  \setlength{\topsep}{3pt plus 1pt minus 1pt}
  \setlength{\itemsep}{1pt plus 1pt minus 1pt}
  \setlength{\parsep}{0pt}
}
  \item We propose a \textbf{latent world-action architecture} with scene registers that decouple global scene conditioning from noisy action queries. The register tokens are trained via visual feature reconstruction and trajectory prediction, which suppresses static background and tightly couples the representations of surrounding traffic and the ego trajectory. These tokens globally modulate the Action Expert to improve action modeling and generation.
  \item We introduce \textbf{world-guided exploration} in control space to address the limitations of undirected SDE sampling in RL for flow matching. Driven by a monotone group utility, ExploreNet queries the shared scene registers to adapt the sampling center to the traffic context. This directed search sharpens the contrast between higher- and lower-reward control sequences within each group, yielding better policy optimization.
  \item We propose \textbf{one-step reinforcement flow distillation}, which converts positive and negative advantages into attractive and repulsive control shifts, respectively. These shifts jointly determine a single flow-matching velocity target for the one-step planner.
  \item Trained \textbf{solely on NAVSIM}, PolarFlow achieves 93.76 PDMS and 93.00 EPDMS on \texttt{navtest}. In zero-shot evaluation, it reaches 0.80\,m mean $L_2$ error and 0.03\% mean collision rate on nuScenes, and state-of-the-art closed-loop results on HUGSIM and WorldEngine.
\end{list}
\endgroup

\section{Related Work}
\label{sec:related}

\begin{figure*}[!t]
  \centering
  \includegraphics[width=\textwidth]{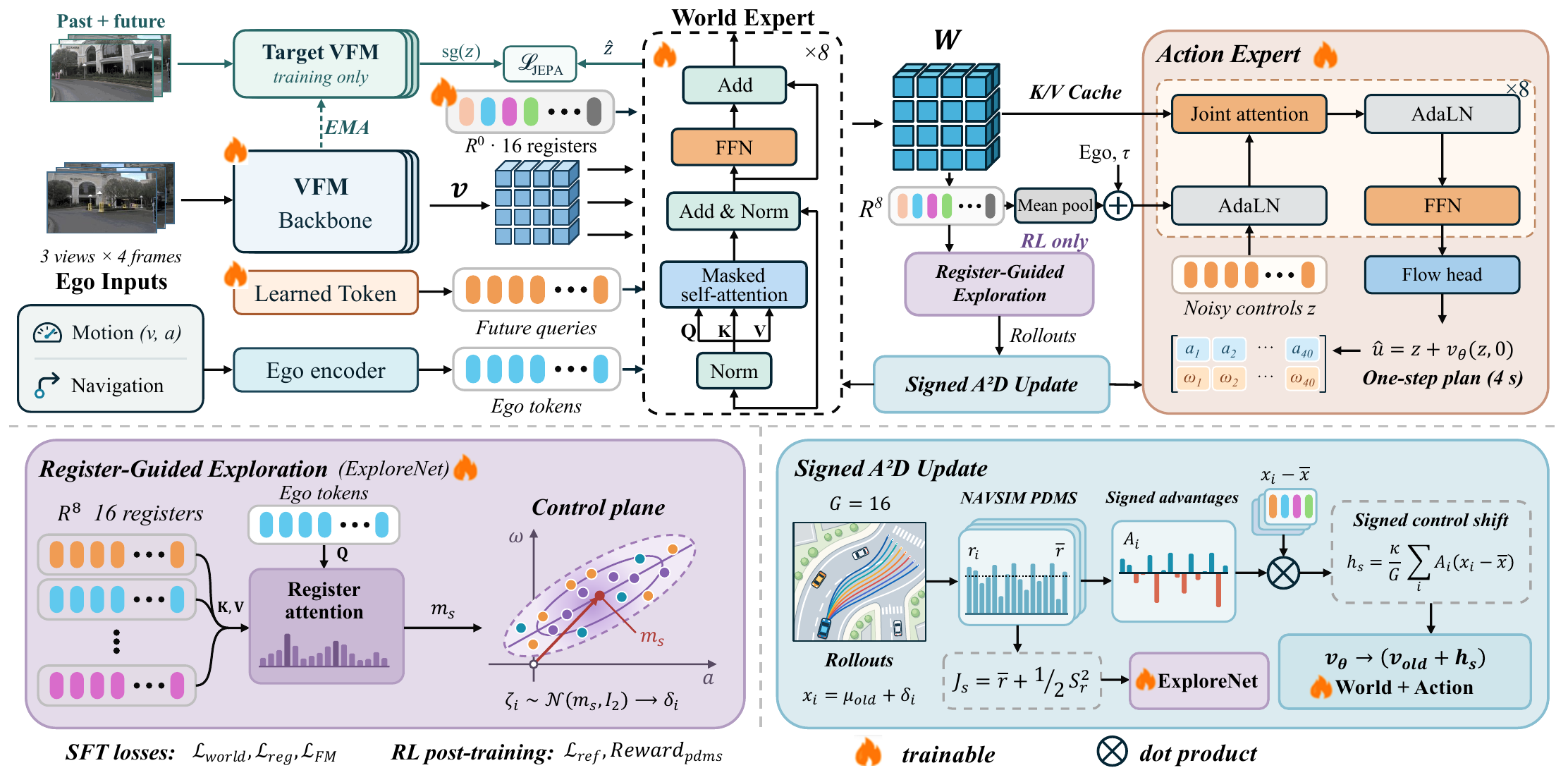}
  \caption{
    \textbf{PolarFlow architecture and training pipeline.}
    \emph{Top.} The Action Expert maps world features and scene registers to a 4\,s control sequence in one step.
    \emph{Bottom left.} ExploreNet queries the registers to shift the sampling center (\cref{sec:method_explore}).
    \emph{Bottom right.} Candidate rewards guide ExploreNet via group utility and both experts via Advantage-Aligned Distillation (Signed A$^2$D Update, \cref{sec:method_distill}).
  }
  \label{fig:architecture}
\end{figure*}

\subsection{Driving World Models and World-Action Models}
\label{sec:related_world}

Driving world models forecast scene evolution via autoregressive generation or video diffusion, supplying scene supervision for motion planning beyond single expert trajectories \cite{yang2024genadvideo,zhang2025epona}. Building on pretrained video generators \cite{wan2025wan}, WAMs couple video prediction with action generation \cite{shi2026drivewam}. DriveVA \cite{liu2026driveva} jointly decodes video and action latents via a DiT decoder, whereas SimWAM \cite{zhao2026simwam} uses an MoT architecture for video and action experts. DriveMoT \cite{liu2026drivemot} adds visual experts to supervise intermediate features during training. SimVTA \cite{jing2026simvta} renders future videos along candidate trajectories in simulation to provide visual feedback during post-training. Predicting pixels requires modeling appearance details that may have little bearing on planning, and iterative denoising adds latency. Instead of pixels, GeoWAM \cite{lu2026geowam} forecasts dense 3D point maps.

Latent world models bypass pixel reconstruction by predicting future visual features. LAW and Drive-JEPA use this task to learn representations for planning \cite{li2025law,wang2026drivejepa}. LWDrive \cite{yang2026lwdrive} refines trajectories with intermediate features learned under future-frame supervision. WA-JEPA \cite{wang2026wajepa} jointly denoises future features and ego trajectories in a shared latent space. FPD-Drive \cite{chen2026fpddrive} transfers multi-trajectory supervision from a teacher with access to future frames to a policy conditioned on current observations.

Dense visual features capture both traffic dynamics and static surroundings. In a flow-based planner, noisy action queries determine which features each control token retrieves. PolarFlow complements joint attention with scene registers that are independent of action noise. The Action Expert pools the registers to condition all control intervals, while ExploreNet attends to the full set to guide exploration.

\subsection{Generative Motion Planning and Action Parameterization}
\label{sec:related_planning}

Early planners such as UniAD regress ego-frame waypoints \cite{hu2023uniad,jiang2023vad,weng2024paradrive}. To model multiple maneuvers, some planners score predefined trajectory anchors \cite{chen2024vadv2,li2024hydramdp,li2025gtrs}. Vision-language-action policies can generate discrete action tokens \cite{zhou2025autovla,li2025drivevlaw0}.

Diffusion and flow matching model continuous trajectory distributions \cite{janner2022diffuser,lipman2023flow}. To reduce latency, DiffusionDrive denoises trajectory anchors in two steps \cite{liao2025diffusiondrive}. For one-step generation, GoalFlow uses goal-point conditioning \cite{xing2025goalflow}, while MeanFuser predicts interval-averaged velocities \cite{geng2025meanflow,wang2026meanfuser}. ManeuverFlow \cite{wei2026maneuverflow} and DrivoR \cite{kirby2026drivor} pair candidate generation with learned trajectory scorers.

Perturbing waypoints independently can violate vehicle kinematics. In robotics, $\pi_0$ \cite{black2025pi0} and GR00T~N1 \cite{nvidia2025groot} apply flow matching to continuous controls. Alpamayo-R1 \cite{wang2025alpamayor1} predicts acceleration and curvature $(a,\kappa)$ and recovers trajectories through unicycle integration. With curvature as a control, heading changes over a fixed interval still depend on speed. PolarFlow uses acceleration and yaw rate $(a,\omega)$, which map linearly to speed and heading increments before kinematic clipping.

\subsection{RL for Generative Driving Policies}
\label{sec:related_rl}

RL post-training mitigates imitation mode collapse by exploring beyond expert demonstrations. Early driving policies such as Roach and RAD apply proximal policy optimization (PPO) \cite{schulman2017ppo} using privileged bird's-eye-view cues \cite{zhang2021roach} or reconstructed 3D environments \cite{gao2025rad}. Without a separate value network, group relative policy optimization (GRPO) estimates advantages from intra-group returns \cite{shao2024deepseekmath}, supporting optimization over discrete action tokens \cite{zhou2025autovla,shang2026dynvla}. For continuous planning, ReCogDrive and DiffusionDriveV2 compute policy likelihoods over stochastic denoising transitions \cite{li2025recogdrive,zou2025diffusiondrivev2}. SimWAM uses Flow-GRPO during training, replacing a subset of deterministic ODE steps with SDE steps \cite{liu2025flowgrpo,zhao2026simwam}. For diffusion GRPO, ExploreNet \cite{li2026explorenet} learns where to concentrate exploration during denoising. Because one-step flows lack intermediate states to perturb and varying initial noise alone yields negligible trajectory diversity, PolarFlow explores directly in control space and distills intra-group reward differences into the one-step velocity field.

\section{Method}
\label{sec:method}

As illustrated in \cref{fig:architecture}, PolarFlow plans trajectories from multi-view historical images, ego motion history, initial speed, and a navigation command. We first pretrain the World Expert through future feature prediction and dual-domain register supervision (\cref{sec:method_world}), and then jointly fine-tune the World Expert and Action Expert on driving demonstrations (\cref{sec:method_mot}). During RL post-training, ExploreNet explores candidate actions in control space guided by the scene registers (\cref{sec:method_explore}), while one-step reinforcement flow distillation updates both experts using the relative advantages of the candidate trajectories (\cref{sec:method_distill}).

\subsection{World Expert and Dual-Domain Scene Registers}
\label{sec:method_world}

A shared VFM extracts patch tokens from past images across all views. These tokens, a joint embedding $E(h^{\mathrm{ego}})$ of ego motion and the navigation command, and $M$ learnable scene registers $R^0$ form the observation group $F_0^0$. We initialize queries for four successive horizons (groups $1$--$4$) from camera centers and viewing rays in the current ego frame. At layer $\ell$, the World Expert updates group $g$ by attending to groups $0$ through $g$,
\[
F_g^\ell = \mathcal{W}_\ell\!\left(F_g^{\ell-1},\, F_{0:g}^{\ell-1}\right), \qquad g = 0, \ldots, 4.
\]
Attention within group $0$ is bidirectional and excludes future queries.

\paragraph{Future feature prediction.}
Following joint-embedding predictive architectures (JEPA), we use a teacher encoder to extract target features $Z_{g,p}$ from future frames. Its parameters track an exponential moving average of the online encoder's weights. We train the prediction head $D_{\mathrm{pred}}$ to map the final queries $F_g^L$ to these targets by minimizing
\[
\mathcal{L}_{\mathrm{world}} = \sum_{g=1}^{4} \sum_{p} w_{g,p}\,\big\|[D_{\mathrm{pred}}(F_g^L)]_p - \operatorname{sg}(Z_{g,p})\big\|_1,
\]
where $p$ indexes patches across views and $\operatorname{sg}$ stops gradients. We supervise all patches and increase $w_{g,p}$ for roads and traffic participants, with equal extra weight per participant.

\paragraph{Dual-domain register supervision.}
The Action Expert pools the registers $R^L$ in $F_0^L$, while ExploreNet attends to the full set. Since future queries can read image patches directly, we supervise the registers with a training-only decoder that takes all keys and values from $R^L$,
\[
b(q) = \operatorname{Attn}\!\left(E_q(q), R^L, R^L\right).
\]
From $b(q)$, the decoder reconstructs the teacher feature at the view, past frame, and location indexed by $q$. For geometric supervision, we widen the expert path to the vehicle's width and project the resulting trajectory onto past front-view images, one future interval at a time. The decoder predicts whether each projection covers the queried location. $\mathcal{L}_{\mathrm{reg}}$ is the weighted sum of the $\ell_1$ reconstruction loss and class-balanced binary cross-entropy over valid regions.

\paragraph{Pretraining objective.}
We apply structured masks to past images. Under masking, $\mathcal{L}_{\mathrm{mask}}$ supervises masked past reconstruction and future prediction, while $\mathcal{L}_{\mathrm{ctx}}$ supervises visible past reconstruction. The pretraining loss is
\begin{equation}
  \mathcal{L}_{\mathrm{pre}} = \mathcal{L}_{\mathrm{world}} + \mathcal{L}_{\mathrm{reg}} + \lambda_m \mathcal{L}_{\mathrm{mask}} + \lambda_{\mathrm{ctx}} \mathcal{L}_{\mathrm{ctx}}.
  \label{eq:pretrain}
\end{equation}

\subsection{Control-Space Flow with Asymmetric MoT}
\label{sec:method_mot}

\paragraph{Asymmetric joint attention.}
For each of the $T$ planning intervals, we model longitudinal acceleration $a_t$ and yaw rate $\omega_t$. The Action Expert, a diffusion Transformer (DiT), embeds each noisy control pair as one action token. At layer $\ell$ of the asymmetric MoT, action queries attend jointly to world ($W$) and action ($A$) tokens,
\[
  O_\ell^A=\operatorname{Attn}\!\left(Q_\ell^A,[K_\ell^W;K_\ell^A],[V_\ell^W;V_\ell^A]\right).
\]
The first two layers read world features only from observation group $0$. Deeper layers also access predicted future features. Since world tokens never attend to actions, we can cache their keys and values once per scene and reuse them across all noise samples.

\paragraph{Scene-register conditioning.}
Joint attention lets each action token select features relevant to its control interval. Even for a fixed scene, this selection depends on the noisy action query. We therefore provide a second source of scene context by pooling the top-layer registers from \cref{sec:method_world} after per-register layer normalization ($\operatorname{LN}$),
\[
  \bar R_s=\frac{1}{M}\sum_{m=1}^{M}\operatorname{LN}(R_{s,m}^L).
\]
All control intervals and noise samples for scene $s$ share $\bar R_s$. Each action block combines it with ego motion history, the navigation command, and flow time $\tau$ to set the AdaLN parameters and residual gates of its attention and feed-forward sublayers.

\paragraph{Flow matching in {\boldmath$(a,\omega)$} space.}
We fit acceleration $a_t$ and curvature $\kappa_t$ to the expert trajectory over each interval of duration $\Delta t$. Using the mean speed $\bar v_t$ over that interval, we convert curvature to yaw rate $\omega_t=\bar v_t\kappa_t$. Before kinematic clipping, $(\Delta v_t,\Delta\psi_t)=\Delta t\,(a_t,\omega_t)$. Straight-line interpolation in control space thus induces linear interpolation of speed and heading increments.

Channel-wise standardization of the $T$ control pairs gives $u\in\mathbb R^D$, with $D=2T$. We draw $z\sim\mathcal N(0,I_D)$ independently of the scene and demonstration. All intervals share a flow time $\tau\in[0,1]$ along the linear path
\[
  u_\tau=(1-\tau)z+\tau u,\qquad \dot u_\tau=u-z.
\]
The scene context $c_s$ includes $\bar R_s$, layer-wise world keys and values, ego motion history, and the navigation command. The Action Expert predicts flow velocities for all intervals in parallel. A diagonal matrix $\Lambda$ weights the two control channels in the flow-matching loss
\[
  \mathcal L_{\mathrm{FM}}=\frac{1}{D}\mathbb E_{s,u,z,\tau}
  \left[\left\|v_\theta(u_\tau,\tau,c_s)-\dot u_\tau\right\|_\Lambda^2\right].
\]
Flow-matching gradients reach the World Expert via both joint attention and AdaLN. During supervised fine-tuning (SFT), we jointly optimize $\theta=(\theta_W,\theta_A)$ while retaining the future prediction and register losses from \cref{sec:method_world},
\begin{equation}
  \mathcal L_{\mathrm{SFT}}=\lambda_{\mathrm{FM}}\mathcal L_{\mathrm{FM}}+\lambda_{\mathrm{world}}\mathcal L_{\mathrm{world}}+\mathcal L_{\mathrm{reg}}.
  \label{eq:sft}
\end{equation}

\subsection{World-Guided Continuous Physical Exploration}
\label{sec:method_explore}

Let $\hat u_\theta(s,z)$ denote the standardized control sequence predicted for scene $s$ from noise $z$. At the flow origin, $u_0=z$ is independent of the scene and demonstration. The velocity that minimizes the expected squared error at $\tau=0$ is $v^\star(z,0,c_s)=\mathbb E[u\mid c_s]-z$. A single Euler step with this predictor yields the same conditional mean for every $z$. We therefore perturb the predicted controls directly. ExploreNet shifts the sampling center for each scene while keeping the perturbation covariance fixed.

\paragraph{Scene-guided control sampling.}
We explore speed and heading changes over the first 2\,s. ExploreNet encodes ego motion history and the navigation command into a query $q_s$ over the scene registers $R_s^L$, producing a 2D sampling center
\begin{equation}
  m_s=\Pi_\delta\!\left(f_\phi\big([q_s,\operatorname{Attn}(q_s,R_s^L,R_s^L)]\big)\right),
  \label{eq:explore_mean}
\end{equation}
where $\Pi_\delta$ projects onto the disk of radius $\sqrt{2\delta}$ so that the whitened Gaussian shift incurs KL divergence $\|m_s\|^2/2 \le \delta$. A fixed linear map $C\in\mathbb{R}^{D\times D}$ transforms white noise into standardized $(a, \omega)$ perturbations with covariance $\Sigma=CC^\top$, and orthonormalizing the two linear speed and heading directions from \cref{sec:method_mot} in whitened space yields $U\in\mathbb{R}^{D\times 2}$. In each round, we freeze the behavior planner $\bar\theta$ and draw $G$ pairs per scene, with all $z_i,\epsilon_i$ drawn independently from $\mathcal N(0,I_D)$. Because the initial prior $p_0(z)=\mathcal N(0,I_D)$ has score $\nabla_z\log p_0(z)=-z$, the one-step SDE drift correction with covariance $\Sigma$ shifts the mean to $\mu_{\bar\theta}(s,z_i)=\hat u_{\bar\theta}(s,z_i)-\tfrac12\Sigma z_i$, yielding candidate control sequences
\[
  x_i=\mu_{\bar\theta}(s,z_i)+\delta_i, \qquad \delta_i=C(Um_s+\epsilon_i).
\]
Setting $C=0$ recovers native ODE sampling, and $m_s=0$ yields scene-agnostic SDE sampling with fixed covariance.

\paragraph{Group utility.}
We denormalize each $x_i$ and integrate the controls from initial speed $v_0$ with a kinematically constrained unicycle model. We compute the PDMS reward $r_i=\mathcal R_s(x_i)\in[0,1]$ separately for each candidate. To favor groups with both high mean reward and clear intra-group separation, we define the $\chi^2$-regularized group utility over the simplex $\Delta_G$ with uniform prior $w^0$ \cite{li2026regressiondiffusion} as
\begin{equation}
  J_\beta(r)=\max_{w\in\Delta_G}\left\{w^\top r-\frac{\beta}{2}\|w-w^0\|^2\right\}.
  \label{eq:group_utility_def}
\end{equation}
Over $\sum_i w_i=1$, optimality gives $\tilde w_i=1/G+(r_i-\bar r)/\beta$ for group mean $\bar r$. Since $r_i-\bar r\ge -(G-1)/G$ on $[0,1]^G$ (attained when $r_i=0$ and all other rewards equal $1$), setting $\beta=G-1$ gives optimal simplex weights $w_i^\star=1/G+(r_i-\bar r)/(G-1)$ and the closed form
\begin{equation}
  J(r)=\bar r+\underbrace{\frac{1}{2(G-1)}\sum_{i=1}^{G}(r_i-\bar r)^2}_{\mathcal C(r)},
  \label{eq:group_utility_closed}
\end{equation}
where the contrast $\mathcal C(r)=\tfrac12 S_r^2$ is half the sample variance.

\paragraph{Updating the sampling center.}
Let $\bar r_{-i}$ denote the mean reward of the other candidates and $A_i=r_i-\bar r_{-i}=\tfrac{G}{G-1}(r_i-\bar r)$ the leave-one-out (LOO) advantage. Replacing $r_i$ with $\bar r_{-i}$ yields a baseline group $r^{(-i)}$ independent of $(z_i,\epsilon_i)$ with utility difference $\Delta J_i=J(r)-J(r^{(-i)})=(A_i+\tfrac12 A_i^2)/G$. Since $U$ has orthonormal columns, $m_s$ enters $\delta_i$ only through $\zeta_i=m_s+U^\top\epsilon_i\sim\mathcal N(m_s,I_2)$, whose score is $\nabla_{m_s}\log p(\zeta_i\mid m_s)=\zeta_i-m_s$. Subtracting the leave-one-out baseline gives the gradient estimator
\begin{equation}
  \widehat{\nabla}_{m_s}\mathbb{E}[J\mid s]=\sum_{i=1}^{G}\Delta J_i\,(\zeta_i-m_s).
  \label{eq:explore_grad}
\end{equation}

\begin{proposition}[Monotone group utility and unbiased LOO gradient]
  \label{prop:explore}
  Let $G\ge2$ and $r\in[0,1]^G$.
  (i) $\beta=G-1$ is the smallest positive coefficient for which the equality-constrained optimizer $\tilde w$ lies in $\Delta_G$ for every such $r$. At this value, $\partial J/\partial r_i=w_i^\star=\tilde w_i\ge0$.
  (ii) $\Delta J_i$ amplifies gains ($A_i>0$) superlinearly and remains strictly negative with quadratic damping for $A_i\in[-1,0)$.
  (iii) With the independent Gaussian draws and per-candidate rewards above, \cref{eq:explore_grad} is unbiased for $\nabla_{m_s}\mathbb E[J\mid s]$.
\end{proposition}
We update $\phi$ by ascending $m_s^\top \operatorname{sg}\!\big(\mbox{$\widehat{\nabla}_{m_s}\mathbb{E}[J\mid s]$}\big)$ through $\Pi_\delta$, stopping gradients at ego and register inputs.

\subsection{One-Step Reinforcement Flow Distillation}
\label{sec:method_distill}

The group utility provides two complementary signals. ExploreNet uses the LOO difference $\Delta J_i$ to shift the sampling center. The planner uses the derivative of the contrast term, $\partial\mathcal C/\partial r_i=A_i/G$, to weight deviations from the mean control sequence. At inference, one Euler step from $z\sim\mathcal N(0,I_D)$ yields 40 standardized control pairs over 4\,s,
\[
  \hat u_\theta(s,z)=z+v_\theta(z,0,c_s).
\]
For fixed $z$, shifts in controls and flow velocity are equal.

\paragraph{Mirror distillation and signed control shift.}
Equal rewards should yield zero control shift even if ExploreNet moves the sampling center. The optimal weights in \cref{eq:group_utility_def} for $r$ and $1-r$ give two targets for each $z$,
\begin{gather}
  w_i^\pm=\frac1G\pm\frac{\partial\mathcal C(r)}{\partial r_i}
         =\frac{1\pm A_i}{G},\label{eq:mirror_weights}\\
  v_s^\pm(z)=\sum_i w_i^\pm(x_i-z)=(\bar x_s-z)\pm\Delta_s,
  \label{eq:shared_direction}
\end{gather}
where $\bar x_s$ is the mean control sequence. The common term $\bar x_s-z$ cancels in the half-difference
\[
  \Delta_s=\frac{v_s^+(z)-v_s^-(z)}{2}
          =\frac1G\sum_i A_i(x_i-\bar x_s).
\]

Fitting $v_s^+$ alone can pull controls toward $\bar x_s$ even when $\Delta_s=0$. The velocity change from the frozen policy is
\[
  d_\theta=v_\theta(z,0,c_s)-
  \underbrace{v_{\bar\theta}(z,0,c_s^{\bar\theta})}_{v_{\mathrm{old}}}.
\]
To cancel this drift, we mirror predictions about $v_{\mathrm{old}}$ at scale $\gamma_B>0$ and fit both targets jointly \cite{zheng2025diffusionnft},
\[
  \mathcal L_{\mathrm{mir}}
  =\frac{\sum_{\pm}\|v_{\mathrm{old}}\pm\gamma_B d_\theta-v_s^\pm(z)\|^2}{2\gamma_B^2}.
\]
The cross terms cancel in the sum, giving
\begin{equation}
  \mathcal L_{\mathrm{mir}}
  =\left\|d_\theta-\frac{\Delta_s}{\gamma_B}\right\|^2
   +\frac{\|v_{\mathrm{old}}-(\bar x_s-z)\|^2}{\gamma_B^2}.
  \label{eq:mirror_decomp}
\end{equation}
Only the first term depends on $\theta$. We scale the sample covariance $\Delta_s$ between rewards and controls \cite{wan2026diffusionart} by $1/\gamma_B$. Sharing $S_B$ preserves relative shift magnitudes across $B$ scenes. For step size $\eta>0$ and $\varepsilon>0$, we set
\begin{gather*}
  S_B^2=\frac{1}{BG}\sum_{s,i}(r_{si}-\bar r_s)^2+\varepsilon,\\
  \kappa=\frac{1}{\gamma_B}=\frac{\eta(G-1)}{G S_B}.
\end{gather*}
The signed Advantage-Aligned Distillation (A$^2$D) update in \cref{fig:architecture} scales $\Delta_s$ by $\kappa$ to give all noise draws in scene $s$ the same control shift
\[
  h_s=\kappa\Delta_s=\frac{\kappa}{G}\sum_i A_{si}(x_{si}-\bar x_s).
\]
Relative to $\bar x_s$, a positive advantage induces attraction toward $x_{si}$ and a negative advantage induces repulsion from it. Expanding $A_{si}$ gives the pairwise form
\begin{equation}
  h_s=\frac{\eta}{G^2 S_B}\sum_{i<j}(r_{si}-r_{sj})(x_{si}-x_{sj}).
  \label{eq:pairwise_shift}
\end{equation}
Adding this shift to the behavior velocity for each $z$ gives
\begin{equation}
  v_{\mathrm{tgt}}(s,z)=v_{\bar\theta}(z,0,c_s^{\bar\theta})+h_s.
  \label{eq:target_vel}
\end{equation}

\begin{proposition}[Mirror equivalence and shift invariance]
 \label{prop:mirror}
 For a fixed group of scored candidates and a frozen behavior policy, the mirror loss equals $\|v_\theta(z,0,c_s)-v_{\mathrm{tgt}}(s,z)\|^2$ up to a constant independent of $\theta$. Translating all candidate controls by the same vector leaves $h_s$ unchanged if their rewards are held fixed.
\end{proposition}
In \cref{eq:pairwise_shift}, each pair contributes a shift toward the higher-reward maneuver in proportion to the absolute reward gap. Ties contribute zero. The shared offset $CUm_s$ cancels, so $m_s$ affects $h_s$ only through rewards.

\begin{table*}[!t]
  \caption{
    \textbf{Single-plan and multi-plan results on NAVSIM \texttt{navtest}.}
    Alongside NAVSIM v1 PDMS and single-stage v2 EPDMS, we report safety, ego progress, and comfort sub-metrics. Dashes indicate unreported metrics. C and L in the Input column denote cameras and LiDAR, respectively. \textbf{Bold} and \underline{underlined} values indicate the best and second-best overall scores within each group.
  }
  \label{tab:main_navsim}
  \centering
  \newcommand{\navdivider}[1]{%
    \multicolumn{19}{@{}c@{}}{\rule[-.43em]{0pt}{1.62em}%
      \leaders\hrule height .53ex depth -.44ex\hfill
      \enspace\textit{#1}\enspace
      \leaders\hrule height .53ex depth -.44ex\hfill\kern0pt}}
  \setlength{\tabcolsep}{1.9pt}
  \setlength{\aboverulesep}{0pt}
  \setlength{\belowrulesep}{0pt}
  \renewcommand{\arraystretch}{1.12}
  \resizebox{\textwidth}{!}{%
  \begin{tabular}{@{}lcc*{5}{r}@{\hspace{8pt}}*{9}{r}@{\hspace{6pt}}>{\columncolor{tabcol}}r>{\columncolor{tabcol}}r@{}}
    \toprule
    \multicolumn{3}{c}{} & \multicolumn{5}{c}{\textbf{NAVSIM v1}} & \multicolumn{9}{c}{\textbf{NAVSIM v2}} & \multicolumn{2}{c}{\textbf{Overall}} \\
    \cmidrule(r){4-8}\cmidrule(r){9-17}\cmidrule(l){18-19}
    \textbf{Method} & Venue & Input & NC & DAC & TTC & Comf. & EP & NC & DAC & DDC & TLC & EP & TTC & LK & HC & EC & \textbf{PDMS}$\uparrow$ & \textbf{EPDMS}$\uparrow$ \\
    \midrule
    Human driver \cite{dauner2024navsim} & NeurIPS'24 & -- & 100.00 & 100.00 & 100.00 & 99.90 & 87.50 & 100.00 & 100.00 & 99.80 & 100.00 & 87.40 & 100.00 & 100.00 & 98.10 & 100.00 & 94.80 & 95.50 \\
    \navdivider{Single-Plan Methods} \\
    TransFuser \cite{chitta2023transfuser} & TPAMI'23 & 3C+L & 97.70 & 92.80 & 92.80 & 100.00 & 79.20 & 97.80 & 92.10 & 99.20 & 99.80 & 87.50 & 96.60 & 95.70 & 98.30 & 88.70 & 84.00 & 83.90 \\
    Epona \cite{zhang2025epona} & ICCV'25 & 1C & 97.90 & 95.10 & 93.80 & 99.90 & 80.40 & 97.20 & 95.60 & 99.30 & 99.70 & 88.40 & 96.40 & 96.90 & 97.90 & 67.60 & 86.20 & 85.00 \\
    DiffusionDrive \cite{liao2025diffusiondrive} & CVPR'25 & 3C+L & 98.20 & 96.20 & 94.70 & 100.00 & 82.20 & 98.20 & 96.20 & 99.50 & 99.80 & 87.40 & 97.30 & 97.00 & 98.30 & 87.40 & 88.10 & 88.20 \\
    MeanFuser \cite{wang2026meanfuser} & CVPR'26 & 1C & 98.60 & 97.00 & 95.00 & 100.00 & 82.80 & 98.30 & 97.20 & 99.60 & 99.80 & 87.60 & 97.40 & 97.30 & 98.30 & 88.20 & 89.00 & 89.50 \\
    ReCogDrive \cite{li2025recogdrive} & ICLR'26 & 3C & 97.90 & 97.30 & 94.90 & 100.00 & 87.30 & 98.30 & 97.70 & 98.40 & 99.80 & 89.90 & 97.40 & 90.90 & 97.80 & 27.60 & 90.80 & 82.70 \\
    DriveVA \cite{liu2026driveva} & ECCV'26 & 1C & 99.20 & 97.50 & 98.70 & 100.00 & 83.50 & 99.07 & 97.63 & 99.72 & 99.85 & 86.90 & 98.70 & 97.79 & 97.92 & 49.15 & 90.90 & 86.51 \\
    WA-JEPA \cite{wang2026wajepa} & arXiv'26 & 4C & 99.50 & 98.30 & 97.70 & 100.00 & 85.00 & 99.40 & 98.20 & 99.70 & 99.90 & 87.80 & 98.90 & 98.30 & 98.30 & 88.10 & 91.80 & \underline{91.70} \\
    SimWAM \cite{zhao2026simwam} & arXiv'26 & 1C & 98.50 & 99.10 & 96.10 & 99.80 & 86.50 & 98.60 & 98.00 & 99.70 & 99.90 & 87.50 & 98.40 & 97.90 & 98.30 & 84.40 & \underline{91.90} & 90.20 \\
    \rowcolor{taboursbase} PolarFlow (SFT) & -- & 3C & 99.17 & 98.46 & 96.49 & 100.00 & 85.06 & 99.17 & 98.46 & 99.65 & 99.87 & 87.59 & 98.58 & 97.97 & 98.38 & 89.40 & 91.33 & 91.66 \\
    \rowcolor{tabours} \textbf{PolarFlow (RL)} & -- & 3C & 98.96 & 99.00 & 95.73 & 100.00 & 91.03 & 98.96 & 99.00 & 99.36 & 99.57 & 93.13 & 98.55 & 97.14 & 98.35 & 88.20 & \textbf{93.76} & \textbf{93.00} \\
    \navdivider{Multi-Plan Methods} \\
    ManeuverFlow-TF \cite{wei2026maneuverflow} & arXiv'26 & 3C+L & 98.42 & 98.01 & 95.19 & 99.99 & 85.36 & 98.38 & 97.94 & 99.41 & 99.76 & 88.75 & 97.75 & 96.86 & 98.32 & 86.54 & 90.58 & 90.14 \\
    LWDrive \cite{yang2026lwdrive} & arXiv'26 & 4C & 98.80 & 98.40 & 96.20 & 99.80 & 87.30 & 98.80 & 98.40 & 99.00 & 99.70 & 90.30 & 98.60 & 96.30 & 97.90 & 73.30 & 92.00 & 89.60 \\
    DrivoR \cite{kirby2026drivor} & CVPR'26 & 3C & 99.00 & 98.90 & 96.70 & 100.00 & 90.00 & 99.30 & 99.20 & 99.70 & 99.80 & 87.40 & 98.80 & 95.80 & 98.00 & 75.50 & 93.70 & 90.70 \\
    Drive-JEPA \cite{wang2026drivejepa} & RA-L'27 & 1C & 99.10 & 98.20 & 96.20 & 99.90 & 91.40 & 98.40 & 98.60 & 99.70 & 99.80 & 91.40 & 97.80 & 97.60 & 97.90 & 76.90 & 93.70 & \underline{90.80} \\
    FPD-Drive-Pro \cite{chen2026fpddrive} & arXiv'26 & 4C & 99.30 & 99.30 & 97.40 & 100.00 & 93.10 & 99.68 & 99.46 & 99.89 & 99.84 & 87.70 & 99.22 & 96.06 & 98.20 & 69.03 & \underline{95.50} & \textbf{90.94} \\
    \rowcolor{tabours} \textbf{PolarFlow + FPD-Pro} & -- & 4C & 99.34 & 99.74 & 97.55 & 100.00 & 94.79 & -- & -- & -- & -- & -- & -- & -- & -- & -- & \textbf{96.55} & -- \\
    \bottomrule
  \end{tabular}}
\end{table*}

\paragraph{Joint post-training.}
We randomly split each group in half and fit the fixed targets in two updates \cite{wan2026diffusionart}. For Gaussian transitions with shared covariance $\Sigma\succ0$, the per-coordinate KL from the behavior planner is $K(d)=\|C^{-1}d\|^2/(2D)$. We set $M_1=1$. In the second half, $M_2=0$ exactly when $K(d_\theta)\ge0.03$ and moving toward the target would increase $K$ to first order. Averaging over all samples in half $j$ gives
\begin{equation}
  \mathcal L_{\mathrm{dist}}^{(j)}
  =\mathbb E_j\!\left[M_j\,\big\|v_\theta(z,0,c_s)
  -\operatorname{sg}[v_{\mathrm{tgt}}(s,z)]\big\|^2\right].
  \label{eq:distill_loss}
\end{equation}
Both updates retain flow matching on demonstrations and use all samples for the KL penalty $\mathcal L_{\mathrm{ref}}$ relative to the frozen SFT planner. With the visual encoder frozen, we optimize
\begin{equation}
  \min_{\theta_W,\theta_A}\;
  \lambda_{\mathrm{dist}}\mathcal L_{\mathrm{dist}}^{(j)}
  +\lambda_{\mathrm{FM}}\mathcal L_{\mathrm{FM}}
  +\lambda_{\mathrm{ref}}\mathcal L_{\mathrm{ref}}.
  \label{eq:rl_total}
\end{equation}
Joint attention and AdaLN carry gradients to the World Expert, whose updated registers guide the next round of planning and exploration.

\section{Experiments}
\label{sec:experiments}

\subsection{Training Data and Evaluation Benchmarks}
\label{sec:exp_setup}

\paragraph{Training data and evaluation protocols.}
All three training stages use the NAVSIM \texttt{navtrain} split \cite{dauner2024navsim}. We evaluate 4\,s planned trajectories across all 12,146 scenes of \texttt{navtest}, reporting NAVSIM v1 PDMS, revised single-stage NAVSIM v2 EPDMS, and their constituent sub-metrics \cite{cao2025pseudosim}. We directly evaluate checkpoints trained on NAVSIM in a zero-shot setting, following the DriveVA protocol \cite{liu2026driveva} for open-loop evaluation on nuScenes \cite{caesar2020nuscenes}.

We evaluate closed-loop driving in HUGSIM \cite{zhou2024hugsim,wang2026wajepa} and WorldEngine \cite{li2026worldengine}. HUGSIM reconstructs photorealistic 3D environments from KITTI-360, nuScenes, PandaSet, and Waymo and updates RGB observations as the ego vehicle moves. We use all 345 scenes in \texttt{prechallenge345} across the Easy, Medium, Hard, and Extreme difficulty levels, with a common 4\,Hz tracker and the Garage evaluator for HD-Score. WorldEngine reconstructs 288 challenging scenes from camera images in \texttt{navtest\_failures}. We report overall score and success rate (SR) in both traffic modes. In reactive mode (R), other vehicles respond to ego maneuvers via the Intelligent Driver Model, whereas in non-reactive mode (NR), they follow their logged trajectories.

\begin{table*}[!t]
  \caption{
    \textbf{Zero-shot open-loop planning on nuScenes.}
    $\checkmark$ indicates training on nuScenes, whereas $\times$ indicates training solely on NAVSIM with direct evaluation under the DriveVA protocol without adaptation. Both PolarFlow SFT checkpoints are evaluated on 4,519 samples across 150 scenes. \textbf{Bold} and \underline{underlined} denote the best and second-best zero-shot results.
  }
  \label{tab:nuscenes_zeroshot}
  \centering
  \begin{small}
    \setlength{\tabcolsep}{5.2pt}
    \setlength{\aboverulesep}{0pt}
    \setlength{\belowrulesep}{0pt}
    \renewcommand{\arraystretch}{1.05}
    \begin{tabular}{@{}lc ccc>{\columncolor{tabcol}}c ccc>{\columncolor{tabcol}}c@{}}
      \toprule
      & \textbf{nuScenes} & \multicolumn{4}{c}{\textbf{$L_2$ (m)}$\downarrow$} & \multicolumn{4}{c}{\textbf{Collision (\%)$\downarrow$}} \\
      \cmidrule(lr){3-6}\cmidrule(lr){7-10}
      \textbf{Method} & \textbf{Fine-tuned} & 1\,s & 2\,s & 3\,s & Avg. & 1\,s & 2\,s & 3\,s & Avg. \\
      \midrule
      ST-P3 \cite{hu2022stp3} & $\checkmark$ & 1.33 & 2.11 & 2.90 & 2.11 & 0.23 & 0.62 & 1.27 & 0.71 \\
      UniAD \cite{hu2023uniad} & $\checkmark$ & 0.48 & 0.96 & 1.65 & 1.03 & 0.05 & 0.17 & 0.71 & 0.31 \\
      VAD-Base \cite{jiang2023vad} & $\checkmark$ & 0.54 & 1.15 & 1.98 & 1.22 & 0.04 & 0.39 & 1.17 & 0.53 \\
      GenAD \cite{zheng2024genad} & $\checkmark$ & 0.36 & 0.83 & 1.55 & 0.91 & 0.06 & 0.23 & 1.00 & 0.43 \\
      Epona \cite{zhang2025epona} & $\checkmark$ & 0.61 & 1.17 & 1.98 & 1.25 & 0.01 & 0.22 & 0.85 & 0.36 \\
      \midrule
      DriveVLA-W0 \cite{li2025drivevlaw0} & $\times$ & 0.43 & 1.26 & 2.60 & 1.43 & 0.22 & 0.66 & 1.42 & 0.77 \\
      GeoWAM \cite{lu2026geowam} & $\times$ & 0.39 & 1.16 & 2.22 & 1.26 & \underline{0.03} & 0.06 & 0.19 & 0.09 \\
      DriveVA \cite{liu2026driveva} & $\times$ & 0.33 & 0.76 & \textbf{1.43} & \underline{0.84} & \textbf{0.00} & 0.07 & 0.12 & 0.06 \\
      DriveWAM \cite{shi2026drivewam} & $\times$ & 0.28 & 0.81 & 1.80 & 0.96 & \textbf{0.00} & 0.05 & 0.14 & 0.06 \\
      SimWAM \cite{zhao2026simwam} & $\times$ & 0.29 & 0.82 & 1.77 & 0.96 & \textbf{0.00} & 0.03 & 0.11 & 0.05 \\
      DriveMoT-DINO \cite{liu2026drivemot} & $\times$ & 0.28 & 0.81 & 1.62 & 0.90 & 0.04 & \textbf{0.01} & \underline{0.06} & \underline{0.04} \\
      \rowcolor{taboursbase} PolarFlow (DINO) & $\times$ & \underline{0.20} & \underline{0.71} & 1.61 & \underline{0.84} & 0.05 & 0.04 & 0.12 & 0.07 \\
      \rowcolor{tabours} \textbf{PolarFlow (V-JEPA)} & $\times$ & \textbf{0.19} & \textbf{0.67} & \underline{1.55} & \textbf{0.80} & \underline{0.03} & \underline{0.02} & \textbf{0.04} & \textbf{0.03} \\
      \bottomrule
    \end{tabular}
  \end{small}
\end{table*}

\begin{table*}[!t]
  \caption{
    \textbf{Zero-shot closed-loop evaluation on HUGSIM and WorldEngine.}
    HUGSIM reports HD-Score across Easy (E), Medium (M), Hard (H), Extreme (X), and Avg.; DrivoR$^\dagger$ HUGSIM scores are quoted from its report. WorldEngine reports overall score and SR in R and NR traffic modes. \textbf{Bold} and \underline{underlined} denote the best and second-best results.
  }
  \label{tab:closedloop_zeroshot}
  \centering
  \begin{small}
    \setlength{\tabcolsep}{5.2pt}
    \setlength{\aboverulesep}{0pt}
    \setlength{\belowrulesep}{0pt}
    \renewcommand{\arraystretch}{1.08}
    \begin{tabular}{@{}l cccc>{\columncolor{tabcol}}c cccc@{}}
      \toprule
      & \multicolumn{5}{c}{\textbf{HUGSIM / HD-Score}$\uparrow$} & \multicolumn{4}{c}{\textbf{WorldEngine}} \\
      \cmidrule(lr){2-6}\cmidrule(lr){7-10}
      \textbf{Method} & E & M & H & X & Avg. & $\mathrm{Score}_{\mathrm{R}}\uparrow$ & $\mathrm{SR}_{\mathrm{R}}$ (\%)$\uparrow$ & $\mathrm{Score}_{\mathrm{NR}}\uparrow$ & $\mathrm{SR}_{\mathrm{NR}}$ (\%)$\uparrow$ \\
      \midrule
      DrivoR$^\dagger$ \cite{kirby2026drivor} & 73.3 & 34.6 & 18.8 & 32.5 & 35.7 & 79.54 & 88.54 & 79.68 & 88.54 \\
      FPD-Drive-Pro \cite{chen2026fpddrive} & 68.38 & 51.85 & 19.23 & 29.27 & 40.57 & 77.24 & 85.76 & 78.31 & 86.11 \\
      WA-JEPA \cite{wang2026wajepa} & 76.11 & 60.12 & 22.41 & 23.32 & 44.03 & 76.41 & 88.54 & 76.02 & \underline{88.89} \\
      \rowcolor{taboursbase} \textbf{PolarFlow (SFT)} & 82.51 & 60.96 & 22.50 & 26.87 & \textbf{46.13} & \underline{85.88} & \textbf{95.49} & \underline{86.60} & \textbf{96.18} \\
      \rowcolor{tabours} \textbf{PolarFlow (RL)} & 78.20 & 54.42 & 24.92 & 32.48 & \underline{45.10} & \textbf{88.79} & \underline{94.79} & \textbf{90.27} & \textbf{96.18} \\
      \bottomrule
    \end{tabular}
  \end{small}
\end{table*}

\paragraph{Implementation details.}
The planner takes three-view historical images, ego motion history, and a navigation command as input. Each view supplies four frames sampled at 2\,Hz, with the front view resized to $256\times512$ and the front-left and front-right views resized to $160\times368$. All three views share a V-JEPA 2.1 ViT-B \cite{murlabadia2026vjepa21} or DINOv3 ViT-B/16 \cite{simeoni2025dinov3} encoder. Both the World Expert and Action Expert use eight Transformer layers with 16 scene registers (0.24B parameters total). Unless noted otherwise, RL samples $G=16$ candidates per scene, and inference predicts a 4\,s control sequence at 10\,Hz in one step.

\subsection{Planning Performance on NAVSIM}
\label{sec:exp_main}

PolarFlow achieves \textbf{93.76 PDMS} and \textbf{93.00 EPDMS} on NAVSIM \texttt{navtest}, ranking first on both metrics among the single-plan methods in \cref{tab:main_navsim}. With one flow step and no external scorer, it outperforms ten-step SimWAM by 1.86 PDMS and four-step WA-JEPA by 1.30 EPDMS.

Using only PDMS as the RL reward raises PDMS by 2.43 points and EPDMS by 1.34 points over the SFT baseline. EP shows the largest gain under both protocols, rising from 85.06 to 91.03 on v1 and from 87.59 to 93.13 on v2. DAC also improves from 98.46 to 99.00, while NC, v1 TTC, v2 LK, and v2 EC decline slightly.

In the multi-plan setting, we generate 64 candidates through augmented search over the predicted $(a, \omega)$ sequence. With a frozen 4-camera FPD-Pro scorer \cite{chen2026fpddrive} selecting the final trajectory, PolarFlow achieves \textbf{96.55 PDMS}, outperforming FPD-Drive-Pro by 1.05 points.

\subsection{Zero-Shot Open-Loop and Closed-Loop Evaluation}
\label{sec:exp_zeroshot}

\paragraph{Zero-shot open-loop generalization.}
On nuScenes, the DINOv3 SFT checkpoint matches DriveVA at 0.84\,m mean $L_2$ error, the best result among the zero-shot baselines. The V-JEPA SFT checkpoint achieves \textbf{0.80\,m} mean $L_2$ error and a \textbf{0.03\%} mean collision rate. Both averages are the lowest in \cref{tab:nuscenes_zeroshot}, which also includes planners fine-tuned on nuScenes.

At the 1\,s and 2\,s horizons, the V-JEPA variant achieves the lowest $L_2$ errors of 0.19\,m and 0.67\,m, respectively. At 3\,s, DriveVA achieves the lowest $L_2$ error (1.43\,m), while PolarFlow (V-JEPA) records the lowest open-loop collision rate (0.04\% versus 0.12\% for DriveVA).

\begin{figure*}[!t]
  \centering
  \includegraphics[width=\textwidth]{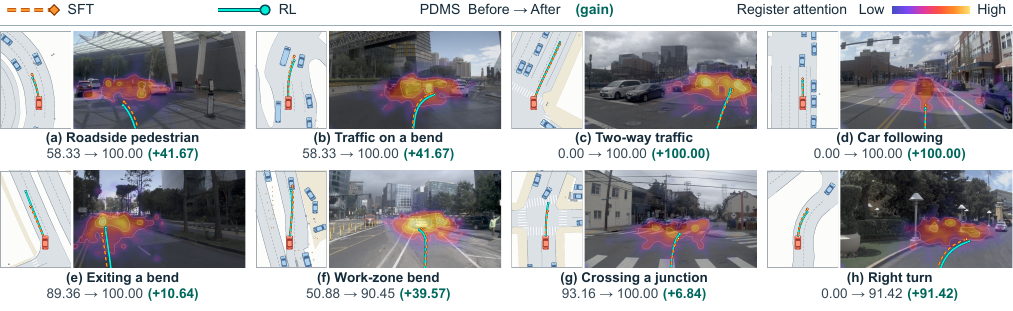}
  \caption{
    \textbf{SFT and RL trajectories with scene-register attention from the RL model.}
    For each scene, the left panel shows the 4\,s SFT (dashed orange) and RL (solid cyan) trajectories in bird's-eye view. Diamonds and circles mark the SFT and RL endpoints, respectively. The right panel overlays both trajectories and the attention heatmap on the front-view image. Below each pair, we report the SFT and RL scores with the PDMS gain in parentheses.
  }
  \label{fig:qualitative}
\end{figure*}

\paragraph{Zero-shot closed-loop generalization.}
We deploy the NAVSIM SFT and RL checkpoints directly in HUGSIM and WorldEngine. Both use one flow step to replan from updated observations at each control cycle.

Across all 345 HUGSIM scenes, we evaluate FPD-Drive-Pro, WA-JEPA, and both PolarFlow checkpoints under the unified 4\,Hz tracker and Garage evaluator. As shown in \cref{tab:closedloop_zeroshot}, the PolarFlow SFT and RL checkpoints reach mean HD-Scores of \textbf{46.13} and 45.10, respectively, outperforming WA-JEPA by 2.10 and 1.07 points and surpassing FPD-Drive-Pro. Among the four uniformly evaluated models, SFT scores highest on Easy and Medium scenes, whereas RL leads on Hard and Extreme scenes. Relative to SFT, RL raises Hard and Extreme scores by 2.42 and 5.61 points, respectively, while scoring lower on Easy and Medium scenes, lowering the overall average by 1.03 points.

On WorldEngine, PolarFlow (RL) scores \textbf{88.79} (R) and \textbf{90.27} (NR), improving on SFT by 2.91 and 3.67 points, respectively. Reactive SR falls from 95.49\% to 94.79\%, while non-reactive SR remains at 96.18\%. Our single-plan policy also outperforms two strong multi-plan baselines from \cref{tab:main_navsim}. Without an external scorer, it leads DrivoR by 9.25 (R) and 10.59 (NR) points and FPD-Drive-Pro by 11.55 (R) and 11.96 (NR) points.

\subsection{Ablation Studies and Visualization}
\label{sec:exp_ablation}

\begin{table}[!t]
  \caption{
    \textbf{Ablation study on NAVSIM v1 \texttt{navtest}.}
    Subscripts denote PDMS changes relative to the SFT baseline $\mathcal{M}_1$. \textbf{Bold} marks the best result.
  }
  \label{tab:ablation}
  \centering
  \begin{small}
    \setlength{\tabcolsep}{3.4pt}
    \setlength{\aboverulesep}{0pt}
    \setlength{\belowrulesep}{0pt}
    \renewcommand{\arraystretch}{1.12}
    \resizebox{\columnwidth}{!}{%
    \begin{tabular}{@{}lllrr@{}}
      \toprule
      \textbf{Training} & \textbf{ID} & \textbf{Variant} & \textbf{EP}$\uparrow$ & \textbf{PDMS}$\uparrow$ \\
      \midrule
      \multirow{2}{*}{(a) SFT} & $\mathcal{M}_0$ & Layer-wise attn.\ (K/V) only & 83.32 & 89.66$_{-1.67}$ \\
                               & $\mathcal{M}_1$ & Layer-wise attn.\ + AdaLN & 85.06 & 91.33\phantom{$_{+0.00}$} \\
      \midrule
      \multirow{2}{*}{(b) Flow-GRPO} & $\mathcal{M}_2$ & 1-step SDE sampling & 85.50 & 91.95$_{+0.62}$ \\
                                     & $\mathcal{M}_3$ & 5-step SDE sampling & 85.17 & 91.17$_{-0.16}$ \\
      \midrule
      \multirow{3}{*}{\shortstack[l]{(c) Attraction\\\phantom{(c) }and Repulsion}} & $\mathcal{M}_4$ & ODE A$^2$D & 87.85 & 91.28$_{-0.05}$ \\
                                          & $\mathcal{M}_5$ & SDE A$^2$D & 89.98 & 93.18$_{+1.85}$ \\
      & \cellcolor{tabours}$\mathcal{M}_6$ & \cellcolor{tabours}\textbf{ExploreNet A$^2$D} & \cellcolor{tabours}\textbf{91.03} & \cellcolor{tabours}\textbf{93.76}$_{+2.43}$ \\
      \bottomrule
    \end{tabular}}
  \end{small}
\end{table}

\paragraph{Register conditioning.}
As shown in \cref{tab:ablation}, both SFT variants retain layer-wise K/V interaction. Supplying the pooled scene registers as an additional AdaLN input shares global scene context across all control intervals, improving EP and raising PDMS by 1.67 points.

\paragraph{One-step reinforcement flow distillation.}
All three A$^2$D variants map positive and negative advantages to one signed velocity target at the flow origin (\cref{sec:method_distill}), avoiding stochastic likelihood ratios. Varying only initial noise, ODE~A$^2$D raises EP to 87.85 yet leaves PDMS slightly below SFT at 91.28 versus 91.33, reflecting limited diversity under noise-only sampling after imitation. Adding fixed-covariance $(a, \omega)$ perturbations in SDE~A$^2$D broadens exploration, lifting EP to 89.98 and PDMS to 93.18, 1.90 points above ODE~A$^2$D. Under the same one-step budget, SDE~A$^2$D outperforms 1-step Flow-GRPO by 1.23 PDMS points and 5-step Flow-GRPO by 2.01 points.

\paragraph{World-guided exploration.}
ExploreNet~A$^2$D improves EP by 1.05 points and PDMS by 0.58 points over SDE~A$^2$D. Conditioned on the scene registers, ExploreNet shifts the speed and heading sampling center while keeping the perturbation covariance fixed. Flow distillation uses positive advantages to reinforce higher-reward maneuvers and negative advantages to suppress lower-reward ones, including those penalized for collisions or off-road deviations.

\paragraph{Trajectory changes and register attention.}
When exiting a bend in \cref{fig:qualitative}e and crossing a junction in \cref{fig:qualitative}g, the RL plan advances 5.54\,m and 2.99\,m farther than SFT over 4\,s, respectively. In the car-following scene of \cref{fig:qualitative}d, both paths nearly coincide, yet RL advances 0.86\,m less to avoid SFT's at-fault collision at 4\,s. During the right turn in \cref{fig:qualitative}h, RL tightens the turning path to stay inside the drivable area. Across all eight scenes in \cref{fig:qualitative}, scene-register attention suppresses static background (sky, trees, and buildings) while focusing on decision-relevant agents and road geometry: roadside pedestrians in panel~(a), traffic along curved and two-way roads in panels~(b) and~(c), lead vehicles in panels~(d) and~(f), work-zone boundaries in panel~(f), and open forward or turning corridors in panels~(e), (g), and~(h). Consistent with \cref{tab:main_navsim}, this focus supports the RL gains in EP and DAC, while more assertive progress trades a slight margin in TTC and NC.

\section{Conclusion}
\label{sec:conclusion}

PolarFlow uses shared scene registers to guide both action generation and control-space exploration. One-step reinforcement flow distillation converts differences in rewards and controls into a single velocity target that jointly updates the world model and planner. Trained solely on NAVSIM, PolarFlow achieves 93.76 PDMS and 93.00 EPDMS on \texttt{navtest} and sets the state of the art in zero-shot planning on nuScenes and closed-loop driving on HUGSIM and WorldEngine. These results show that world-guided exploration can help a planner generalize to new driving environments while preserving one-step inference.

\bibliography{references}

@inproceedings{hu2023uniad,
  title     = {Planning-Oriented Autonomous Driving},
  author    = {Hu, Yihan and Yang, Jiazhi and Chen, Li and Li, Keyu and Sima, Chonghao and Zhu, Xizhou and Chai, Siqi and Du, Senyao and Lin, Tianwei and Wang, Wenhai and Lu, Lewei and Jia, Xiaosong and Liu, Qiang and Dai, Jifeng and Qiao, Yu and Li, Hongyang},
  booktitle = {Proceedings of the IEEE/CVF Conference on Computer Vision and Pattern Recognition (CVPR)},
  year      = {2023}
}

@inproceedings{jiang2023vad,
  title     = {{VAD}: Vectorized Scene Representation for Efficient Autonomous Driving},
  author    = {Jiang, Bo and Chen, Shaoyu and Xu, Qing and Liao, Bencheng and Chen, Jiajie and Zhou, Helong and Zhang, Qian and Liu, Wenyu and Huang, Chang and Wang, Xinggang},
  booktitle = {Proceedings of the IEEE/CVF International Conference on Computer Vision (ICCV)},
  year      = {2023}
}

@inproceedings{weng2024paradrive,
  title     = {{PARA-Drive}: Parallelized Architecture for Real-Time Autonomous Driving},
  author    = {Weng, Xinshuo and Ivanovic, Boris and Wang, Yan and Wang, Yue and Pavone, Marco},
  booktitle = {Proceedings of the IEEE/CVF Conference on Computer Vision and Pattern Recognition (CVPR)},
  year      = {2024}
}

@article{chen2026fpddrive,
  title   = {{FPD-Drive}: Future Policy Distillation for End-to-End Autonomous Driving},
  author  = {Chen, Li-Heng and Chen, Qifeng and Wu, Chengwei and Zhang, Yingjie and Yang, Sheng and Fu, Hongbo and Ren, Shaoqing},
  journal = {arXiv preprint arXiv:2610.13232},
  year    = {2026}
}

@inproceedings{bansal2019chauffeurnet,
  title     = {{ChauffeurNet}: Learning to Drive by Imitating the Best and Synthesizing the Worst},
  author    = {Bansal, Mayank and Krizhevsky, Alex and Ogale, Abhijit},
  booktitle = {Robotics: Science and Systems (RSS)},
  year      = {2019}
}

@inproceedings{codevilla2019limitations,
  title     = {Exploring the Limitations of Behavior Cloning for Autonomous Driving},
  author    = {Codevilla, Felipe and Santana, Eder and L{\'o}pez, Antonio M. and Gaidon, Adrien},
  booktitle = {Proceedings of the IEEE/CVF International Conference on Computer Vision (ICCV)},
  year      = {2019}
}

@article{zhao2026simwam,
  title   = {{SimWAM}: A Simple World Action Model for End-to-End Autonomous Driving},
  author  = {Zhao, Zongchuang and Zhou, Xin and Xu, Tianyang and Sun, Zhengyang and Zhou, Kaixuan and Wu, Yu and Li, Honglin and Liang, Dingkang and Bai, Xiang},
  journal = {arXiv preprint arXiv:2608.07468},
  year    = {2026}
}

@article{wang2026wajepa,
  title   = {{WA-JEPA}: Rethinking the Video {JEPA} Paradigm for World-Action Modeling in Autonomous Driving},
  author  = {Wang, Xinlin and Xiang, Yujiao and Zhou, Yuheng and Wang, Jingqi and Huang, Minqing and Huang, Jiajie and Wei, Dongxu and Zhou, Tingguang and Wang, Xiyang and Chen, Gong and Xu, Zhi and Tan, Feiyang and Zhou, Hangning and Yang, Mu},
  journal = {arXiv preprint arXiv:2608.20974},
  year    = {2026}
}

@article{assran2025vjepa2,
  title   = {{V-JEPA 2}: Self-Supervised Video Models Enable Understanding, Prediction and Planning},
  author  = {Assran, Mido and Bardes, Adrien and Fan, David and Garrido, Quentin and Howes, Russell and Komeili, Mojtaba and Muckley, Matthew and Rizvi, Ammar and Roberts, Claire and Sinha, Koustuv and Zholus, Artem and Arnaud, Sergio and Gejji, Abha and Martin, Ada and Hogan, Francois Robert and Dugas, Daniel and Bojanowski, Piotr and Khalidov, Vasil and Labatut, Patrick and Massa, Francisco and Szafraniec, Marc and Krishnakumar, Kapil and Li, Yong and Ma, Xiaodong and Chandar, Sarath and Meier, Franziska and LeCun, Yann and Rabbat, Michael and Ballas, Nicolas},
  journal = {arXiv preprint arXiv:2506.09985},
  year    = {2025}
}

@inproceedings{liu2025flowgrpo,
  title     = {{Flow-GRPO}: Training Flow Matching Models via Online {RL}},
  author    = {Liu, Jie and Liu, Gongye and Liang, Jiajun and Li, Yangguang and Liu, Jiaheng and Wang, Xintao and Wan, Pengfei and Zhang, Di and Ouyang, Wanli},
  booktitle = {Advances in Neural Information Processing Systems (NeurIPS)},
  year      = {2025}
}

@inproceedings{dauner2024navsim,
  title     = {{NAVSIM}: Data-Driven Non-Reactive Autonomous Vehicle Simulation and Benchmarking},
  author    = {Dauner, Daniel and Hallgarten, Marcel and Li, Tianyu and Weng, Xinshuo and Huang, Zhiyu and Yang, Zetong and Li, Hongyang and Gilitschenski, Igor and Ivanovic, Boris and Pavone, Marco and Geiger, Andreas and Chitta, Kashyap},
  booktitle = {Advances in Neural Information Processing Systems (NeurIPS)},
  year      = {2024}
}

@inproceedings{caesar2020nuscenes,
  title     = {{nuScenes}: A Multimodal Dataset for Autonomous Driving},
  author    = {Caesar, Holger and Bankiti, Varun and Lang, Alex H. and Vora, Sourabh and Liong, Venice Erin and Xu, Qiang and Krishnan, Anush and Pan, Yu and Baldan, Giancarlo and Beijbom, Oscar},
  booktitle = {Proceedings of the IEEE/CVF Conference on Computer Vision and Pattern Recognition (CVPR)},
  year      = {2020}
}

@inproceedings{yang2024genadvideo,
  title = {Generalized Predictive Model for Autonomous Driving},
  author = {Yang, Jiazhi and Gao, Shenyuan and Qiu, Yihang and Chen, Li and Li, Tianyu and Dai, Bo and Chitta, Kashyap and Wu, Penghao and Zeng, Jia and Luo, Ping and Zhang, Jun and Geiger, Andreas and Qiao, Yu and Li, Hongyang},
  booktitle = {Proceedings of the IEEE/CVF Conference on Computer Vision and Pattern Recognition (CVPR)},
  year = {2024}
}

@inproceedings{zhang2025epona,
  title     = {Epona: Autoregressive Diffusion World Model for Autonomous Driving},
  author    = {Zhang, Kaiwen and Tang, Zhenyu and Hu, Xiaotao and Pan, Xingang and Guo, Xiaoyang and Liu, Yuan and Huang, Jingwei and Yuan, Li and Zhang, Qian and Long, Xiaoxiao and Cao, Xun and Yin, Wei},
  booktitle = {Proceedings of the IEEE/CVF International Conference on Computer Vision (ICCV)},
  year      = {2025}
}

@article{wan2025wan,
  title = {{Wan}: Open and Advanced Large-Scale Video Generative Models},
  author = {{Wan Team}},
  journal = {arXiv preprint arXiv:2503.20314},
  year = {2025}
}

@article{liang2025mot,
  title   = {Mixture-of-Transformers: A Sparse and Scalable Architecture for Multi-Modal Foundation Models},
  author  = {Liang, Weixin and Yu, Lili and Luo, Liang and Iyer, Srini and Dong, Ning and Zhou, Chunting and Ghosh, Gargi and Lewis, Mike and Yih, Wen-tau and Zettlemoyer, Luke and Lin, Xi Victoria},
  journal = {Transactions on Machine Learning Research (TMLR)},
  year    = {2025}
}

@inproceedings{liu2026driveva,
  title     = {{DriveVA}: Video Action Models Are Zero-Shot Drivers},
  author    = {Liu, Mengmeng and Zhang, Diankun and Liu, Jiuming and Cui, Jianfeng and Xie, Hongwei and Chen, Guang and Ye, Hangjun and Yang, Michael Ying and Nex, Francesco and Cheng, Hao},
  booktitle = {European Conference on Computer Vision (ECCV)},
  year      = {2026}
}

@inproceedings{shi2026drivewam,
  title     = {{DriveWAM}: Video Generative Priors Enable Scalable World-Action Modeling for Autonomous Driving},
  author    = {Shi, Chen and Xu, Jinrui and Shi, Shaoshuai and Sheng, Kehua and Zhang, Bo and Jiang, Li},
  booktitle = {Advances in Neural Information Processing Systems (NeurIPS)},
  year      = {2026}
}

@article{lu2026geowam,
  title   = {{GeoWAM}: Visual Geometry World Action Models for Autonomous Driving},
  author  = {Lu, Yiren and Ye, Xin and Liu, Jiaming and Jacobson, Philip and Yao, Jin and Chen, Yi-Chung and Merino, Liam and Kurra, Dhruva Dixith and Cai, Min and Lampo, Tom and Yin, Yu and Guo, Danhua and Yaman, Burhan},
  journal = {arXiv preprint arXiv:2608.23486},
  year    = {2026}
}

@article{liu2026drivemot,
  title   = {{DriveMoT}: A Mixture of Transformers with Plug-in Visual Experts for Driving World Action Modeling},
  author  = {Liu, Jiaming and Ye, Xin and Jacobson, Philip and Park, Sungheon and Merino, Liam and Li, Zhen and Zhang, Yimeng and Yaman, Burhan},
  journal = {arXiv preprint arXiv:2612.12541},
  year    = {2026}
}

@article{jing2026simvta,
  title   = {{SimVTA}: Simulation-Grounded Video-Trajectory Alignment for Driving World Action Models},
  author  = {Jing, Changhui and Tian, Haochen and Li, Hongchen and Li, Tianyu and Wang, Caojun and Zhang, Zihao and Liu, Yanhao and Xie, Chengen and Li, Bailin and Zhao, Hao and Yang, Zhenjie},
  journal = {arXiv preprint arXiv:2610.13781},
  year    = {2026}
}

@inproceedings{li2025law,
  title     = {Enhancing End-to-End Autonomous Driving with Latent World Model},
  author    = {Li, Yingyan and Fan, Lue and He, Jiawei and Wang, Yuqi and Chen, Yuntao and Zhang, Zhaoxiang and Tan, Tieniu},
  booktitle = {International Conference on Learning Representations (ICLR)},
  year      = {2025}
}

@article{wang2026drivejepa,
  title   = {{Drive-JEPA}: Video {JEPA} Meets Multimodal Trajectory Distillation for End-to-End Driving},
  author  = {Wang, Linhan and Yang, Zichong and Bai, Chen and Zhang, Guoxiang and Liu, Xiaotong and Zheng, Xiaoyin and Long, Xiao-Xiao and Lu, Chang-Tien and Lu, Cheng},
  journal = {IEEE Robotics and Automation Letters (RA-L)},
  volume  = {12},
  number  = {2},
  pages   = {2337--2344},
  year    = {2027}
}

@article{yang2026lwdrive,
  title   = {{LWDrive}: Layer-Wise World-Model-Guided Vision-Language Model Planning for Autonomous Driving},
  author  = {Yang, Chen and Wei, Yuhao and Xu, Ze and Zou, Ziheng and Liang, Shuang and Ouyang, Delin and Qi, Lingfeng and Li, Jie and Li, Guofa},
  journal = {arXiv preprint arXiv:2606.29879},
  year    = {2026}
}

@inproceedings{chen2024vadv2,
  title     = {{VADv2}: End-to-End Vectorized Autonomous Driving via Probabilistic Planning},
  author    = {Chen, Shaoyu and Jiang, Bo and Gao, Hao and Liao, Bencheng and Xu, Qing and Zhang, Qian and Huang, Chang and Liu, Wenyu and Wang, Xinggang},
  booktitle = {International Conference on Learning Representations (ICLR)},
  year      = {2026}
}

@article{li2024hydramdp,
  title   = {{Hydra-MDP}: End-to-End Multimodal Planning with Multi-Target Hydra-Distillation},
  author  = {Li, Zhenxin and Li, Kailin and Wang, Shihao and Lan, Shiyi and Yu, Zhiding and Ji, Yishen and Li, Zhiqi and Zhu, Ziyue and Kautz, Jan and Wu, Zuxuan and Jiang, Yu-Gang and Alvarez, Jose M.},
  journal = {arXiv preprint arXiv:2406.06978},
  year    = {2024}
}

@article{li2025gtrs,
  title   = {Generalized Trajectory Scoring for End-to-End Multimodal Planning},
  author  = {Li, Zhenxin and Yao, Wenhao and Wang, Zi and Sun, Xinglong and Chen, Joshua and Chang, Nadine and Shen, Maying and Wu, Zuxuan and Lan, Shiyi and Alvarez, Jose M.},
  journal = {arXiv preprint arXiv:2506.06664},
  year    = {2025}
}

@inproceedings{zhou2025autovla,
  title     = {{AutoVLA}: A Vision-Language-Action Model for End-to-End Autonomous Driving with Adaptive Reasoning and Reinforcement Fine-Tuning},
  author    = {Zhou, Zewei and Cai, Tianhui and Zhao, Seth Z. and Zhang, Yun and Huang, Zhiyu and Zhou, Bolei and Ma, Jiaqi},
  booktitle = {Advances in Neural Information Processing Systems (NeurIPS)},
  year      = {2025}
}

@inproceedings{li2025drivevlaw0,
  title     = {{DriveVLA-W0}: World Models Amplify Data Scaling Law in Autonomous Driving},
  author    = {Li, Yingyan and Shang, Shuyao and Liu, Weisong and Zhan, Bing and Wang, Haochen and Wang, Yuqi and Chen, Yuntao and Wang, Xiaoman and An, Yasong and Tang, Chufeng and Hou, Lu and Fan, Lue and Zhang, Zhaoxiang},
  booktitle = {International Conference on Learning Representations (ICLR)},
  year      = {2026}
}

@inproceedings{janner2022diffuser,
  title     = {Planning with Diffusion for Flexible Behavior Synthesis},
  author    = {Janner, Michael and Du, Yilun and Tenenbaum, Joshua B. and Levine, Sergey},
  booktitle = {Proceedings of the 39th International Conference on Machine Learning (ICML)},
  year      = {2022}
}

@inproceedings{lipman2023flow,
  title     = {Flow Matching for Generative Modeling},
  author    = {Lipman, Yaron and Chen, Ricky T. Q. and Ben-Hamu, Heli and Nickel, Maximilian and Le, Matt},
  booktitle = {International Conference on Learning Representations (ICLR)},
  year      = {2023}
}

@inproceedings{liao2025diffusiondrive,
  title     = {{DiffusionDrive}: Truncated Diffusion Model for End-to-End Autonomous Driving},
  author    = {Liao, Bencheng and Chen, Shaoyu and Yin, Haoran and Jiang, Bo and Wang, Cheng and Yan, Sixu and Zhang, Xinbang and Li, Xiangyu and Zhang, Ying and Zhang, Qian and Wang, Xinggang},
  booktitle = {Proceedings of the IEEE/CVF Conference on Computer Vision and Pattern Recognition (CVPR)},
  year      = {2025}
}

@inproceedings{xing2025goalflow,
  title     = {{GoalFlow}: Goal-Driven Flow Matching for Multimodal Trajectories Generation in End-to-End Autonomous Driving},
  author    = {Xing, Zebin and Zhang, Xingyu and Hu, Yang and Jiang, Bo and He, Tong and Zhang, Qian and Long, Xiaoxiao and Yin, Wei},
  booktitle = {Proceedings of the IEEE/CVF Conference on Computer Vision and Pattern Recognition (CVPR)},
  year      = {2025}
}

@inproceedings{geng2025meanflow,
  title     = {Mean Flows for One-Step Generative Modeling},
  author    = {Geng, Zhengyang and Deng, Mingyang and Bai, Xingjian and Kolter, Zico and He, Kaiming},
  booktitle = {Advances in Neural Information Processing Systems (NeurIPS)},
  year      = {2025}
}

@inproceedings{wang2026meanfuser,
  title     = {{MeanFuser}: Fast One-Step Multi-Modal Trajectory Generation and Adaptive Reconstruction via {MeanFlow} for End-to-End Autonomous Driving},
  author    = {Wang, Junli and Zheng, Yinan and Liu, Xueyi and Xing, Zebin and Li, Pengfei and Ma, Kun and Ye, Hangjun and Chen, Guang and Li, Guang and Chen, Long and Xia, Zhongpu and Zhang, Qichao},
  booktitle = {Proceedings of the IEEE/CVF Conference on Computer Vision and Pattern Recognition (CVPR)},
  year      = {2026}
}

@article{wei2026maneuverflow,
  title   = {{ManeuverFlow}: Maneuver Hypothesis Generation with Future Evidence for Trajectory Evaluation and Refinement in End-to-End Autonomous Driving},
  author  = {Wei, Yuhao and Chen, Yong and Yang, Chen and Wang, Yingchen and Ouyang, Delin and Qi, Lingfeng and Lan, Qi and Zhang, Zhanhua and Li, Jie and Li, Guofa},
  journal = {arXiv preprint arXiv:2610.13409},
  year    = {2026}
}

@inproceedings{kirby2026drivor,
  title     = {Driving on Registers},
  author    = {Kirby, Ellington and Boulch, Alexandre and Xu, Yihong and Yin, Yuan and Puy, Gilles and Zablocki, {\'E}loi and Bursuc, Andrei and Gidaris, Spyros and Marlet, Renaud and Bartoccioni, Florent and Cao, Anh-Quan and Samet, Nermin and Vu, Tuan-Hung and Cord, Matthieu},
  booktitle = {Proceedings of the IEEE/CVF Conference on Computer Vision and Pattern Recognition (CVPR)},
  year      = {2026}
}

@inproceedings{black2025pi0,
  title     = {{$\pi_0$}: A Vision-Language-Action Flow Model for General Robot Control},
  author    = {Black, Kevin and Brown, Noah and Driess, Danny and Esmail, Adnan and Equi, Michael and Finn, Chelsea and Fusai, Niccolo and Groom, Lachy and Hausman, Karol and Ichter, Brian and Jakubczak, Szymon and Jones, Tim and Ke, Liyiming and Levine, Sergey and Li-Bell, Adrian and Mothukuri, Mohith and Nair, Suraj and Pertsch, Karl and Shi, Lucy Xiaoyang and Tanner, James and Vuong, Quan and Walling, Anna and Wang, Haohuan and Zhilinsky, Ury},
  booktitle = {Robotics: Science and Systems (RSS)},
  year      = {2025}
}

@article{nvidia2025groot,
  title = {{GR00T N1}: An Open Foundation Model for Generalist Humanoid Robots},
  author = {{NVIDIA} and Bjorck, Johan and Casta{\~n}eda, Fernando and Cherniadev, Nikita and Da, Xingye and Ding, Runyu and Fan, Linxi and Fang, Yu and Fox, Dieter and Hu, Fengyuan and others},
  journal = {arXiv preprint arXiv:2503.14734},
  year = {2025}
}

@article{wang2025alpamayor1,
  title   = {{Alpamayo-R1}: Bridging Reasoning and Action Prediction for Generalizable Autonomous Driving in the Long Tail},
  author  = {Wang, Yan and Luo, Wenjie and Bai, Junjie and Cao, Yulong and Che, Tong and Chen, Ke and Chen, Yuxiao and Diamond, Jenna and Ding, Yifan and Ding, Wenhao and others},
  journal = {arXiv preprint arXiv:2511.00088},
  year    = {2025}
}

@inproceedings{zhang2021roach,
  title     = {End-to-End Urban Driving by Imitating a Reinforcement Learning Coach},
  author    = {Zhang, Zhejun and Liniger, Alexander and Dai, Dengxin and Yu, Fisher and Van Gool, Luc},
  booktitle = {Proceedings of the IEEE/CVF International Conference on Computer Vision (ICCV)},
  year      = {2021}
}

@article{schulman2017ppo,
  title   = {Proximal Policy Optimization Algorithms},
  author  = {Schulman, John and Wolski, Filip and Dhariwal, Prafulla and Radford, Alec and Klimov, Oleg},
  journal = {arXiv preprint arXiv:1707.06347},
  year    = {2017}
}

@inproceedings{gao2025rad,
  title     = {{RAD}: Training an End-to-End Driving Policy via Large-Scale {3DGS}-based Reinforcement Learning},
  author    = {Gao, Hao and Chen, Shaoyu and Jiang, Bo and Liao, Bencheng and Shi, Yiang and Guo, Xiaoyang and Pu, Yuechuan and Yin, Haoran and Li, Xiangyu and Zhang, Xinbang and Zhang, Ying and Liu, Wenyu and Zhang, Qian and Wang, Xinggang},
  booktitle = {Advances in Neural Information Processing Systems (NeurIPS)},
  year      = {2025}
}

@article{shao2024deepseekmath,
  title   = {{DeepSeekMath}: Pushing the Limits of Mathematical Reasoning in Open Language Models},
  author  = {Shao, Zhihong and Wang, Peiyi and Zhu, Qihao and Xu, Runxin and Song, Junxiao and Bi, Xiao and Zhang, Haowei and Zhang, Mingchuan and Li, Y. K. and Wu, Y. and Guo, Daya},
  journal = {arXiv preprint arXiv:2402.03300},
  year    = {2024}
}

@inproceedings{shang2026dynvla,
  title     = {{DynVLA}: Learning World Dynamics for Action Reasoning in Autonomous Driving},
  author    = {Shang, Shuyao and Zhan, Bing and Yan, Yunfei and Wang, Yuqi and Li, Yingyan and An, Yasong and Wang, Xiaoman and Liu, Jierui and Hou, Lu and Fan, Lue and Zhang, Zhaoxiang and Tan, Tieniu},
  booktitle = {Proceedings of the 43rd International Conference on Machine Learning (ICML)},
  year      = {2026}
}

@inproceedings{li2025recogdrive,
  title     = {{ReCogDrive}: A Reinforced Cognitive Framework for End-to-End Autonomous Driving},
  author    = {Li, Yongkang and Xiong, Kaixin and Guo, Xiangyu and Li, Fang and Yan, Sixu and Xu, Gangwei and Zhou, Lijun and Chen, Long and Sun, Haiyang and Wang, Bing and Ma, Kun and Chen, Guang and Ye, Hangjun and Liu, Wenyu and Wang, Xinggang},
  booktitle = {International Conference on Learning Representations (ICLR)},
  year      = {2026}
}

@article{zou2025diffusiondrivev2,
  title   = {{DiffusionDriveV2}: Reinforcement Learning-Constrained Truncated Diffusion Modeling in End-to-End Autonomous Driving},
  author  = {Zou, Jialv and Chen, Shaoyu and Liao, Bencheng and Zheng, Zhiyu and Song, Yuehao and Zhang, Lefei and Zhang, Qian and Liu, Wenyu and Wang, Xinggang},
  journal = {arXiv preprint arXiv:2512.07745},
  year    = {2025}
}

@inproceedings{peebles2023dit,
  author = {Peebles, William and Xie, Saining},
  title = {Scalable Diffusion Models with Transformers},
  booktitle = {Proceedings of the IEEE/CVF International Conference on Computer Vision (ICCV)},
  year = {2023}
}

@article{li2026explorenet,
  title   = {{ExploreNet}: Learning Where to Explore in Diffusion {GRPO}},
  author  = {Li, Shuyue Stella and Han, Xiaochuang and Tsvetkov, Yulia and Zettlemoyer, Luke},
  journal = {arXiv preprint arXiv:2609.38329},
  year    = {2026}
}

@article{li2026regressiondiffusion,
  title = {Elucidating the Design Space of Regression-based Diffusion Reinforcement Learning},
  author = {Li, Toyota and Zhao, David and Zhao, Alan},
  journal = {arXiv preprint arXiv:2609.33444},
  year = {2026}
}

@article{wan2026diffusionart,
  title   = {{DiffusionART}: Efficient, Stable and Scalable Reinforcement of Diffusion Models},
  author  = {Wan, Zhenglin and Chen, Jiayu and Zhang, Zhengfeiyang and Zhou, Pengfei and Zhao, Wangbo and Kong, Fangyuan and Wan, Pengfei and Gai, Kun and You, Yang},
  journal = {arXiv preprint arXiv:2610.12572},
  year    = {2026}
}

@inproceedings{zheng2025diffusionnft,
  title     = {{DiffusionNFT}: Online Diffusion Reinforcement with Forward Process},
  author    = {Zheng, Kaiwen and Chen, Huayu and Ye, Haotian and Wang, Haoxiang and Zhang, Qinsheng and Jiang, Kai and Su, Hang and Ermon, Stefano and Zhu, Jun and Liu, Ming-Yu},
  booktitle = {International Conference on Learning Representations (ICLR)},
  year      = {2026}
}

@inproceedings{cao2025pseudosim,
  title     = {Pseudo-Simulation for Autonomous Driving},
  author    = {Cao, Wei and Hallgarten, Marcel and Li, Tianyu and Dauner, Daniel and Gu, Xunjiang and Wang, Caojun and Miron, Yakov and Aiello, Marco and Li, Hongyang and Gilitschenski, Igor and Ivanovic, Boris and Pavone, Marco and Geiger, Andreas and Chitta, Kashyap},
  booktitle = {Conference on Robot Learning (CoRL)},
  year      = {2025}
}

@article{zhou2024hugsim,
  title   = {{HUGSIM}: A Real-Time, Photo-Realistic and Closed-Loop Simulator for Autonomous Driving},
  author  = {Zhou, Hongyu and Lin, Longzhong and Wang, Jiabao and Lu, Yichong and Bai, Dongfeng and Liu, Bingbing and Wang, Yue and Geiger, Andreas and Liao, Yiyi},
  journal = {IEEE Transactions on Pattern Analysis and Machine Intelligence (TPAMI)},
  volume  = {48},
  number  = {4},
  pages   = {4673--4691},
  year    = {2026}
}

@article{li2026worldengine,
  title   = {{World Engine}: Towards the Era of Post-Training for Autonomous Driving},
  author  = {Li, Tianyu and Chen, Li and Wang, Caojun and Liu, Haochen and Chitta, Kashyap and Yang, Zhenjie and Lu, Yuhang and Ye, Naisheng and Qiu, Yihang and Wang, Yufei and Zou, Luoxi and Peng, Jiaxin and Pan, Jin and Su, Zhaoyu and Bursuc, Andrei and Li, Shengbo Eben and Geiger, Andreas and Su, Peng and Li, Hongyang},
  journal = {arXiv preprint arXiv:2606.19836},
  year    = {2026}
}

@article{murlabadia2026vjepa21,
  title   = {{V-JEPA 2.1}: Unlocking Dense Features in Video Self-Supervised Learning},
  author  = {Mur-Labadia, Lorenzo and Muckley, Matthew J. and Bar, Amir and Assran, Mido and Sinha, Koustuv and Rabbat, Mike and LeCun, Yann and Ballas, Nicolas and Bardes, Adrien},
  journal = {arXiv preprint arXiv:2603.14482},
  year    = {2026}
}

@article{simeoni2025dinov3,
  author = {Sim{\'e}oni, Oriane and Vo, Huy V. and Seitzer, Maximilian and Baldassarre, Federico and Oquab, Maxime and Jose, Cijo and Khalidov, Vasil and Szafraniec, Marc and Yi, Seungeun and Ramamonjisoa, Micha{\"e}l and others},
  title = {{DINOv3}},
  journal = {arXiv preprint arXiv:2508.10104},
  year = {2025}
}

@article{chitta2023transfuser,
  title   = {{TransFuser}: Imitation with Transformer-Based Sensor Fusion for Autonomous Driving},
  author  = {Chitta, Kashyap and Prakash, Aditya and Jaeger, Bernhard and Yu, Zehao and Renz, Katrin and Geiger, Andreas},
  journal = {IEEE Transactions on Pattern Analysis and Machine Intelligence (TPAMI)},
  volume  = {45},
  number  = {11},
  pages   = {12878--12895},
  year    = {2023}
}

@inproceedings{hu2022stp3,
  title     = {{ST-P3}: End-to-End Vision-Based Autonomous Driving via Spatial-Temporal Feature Learning},
  author    = {Hu, Shengchao and Chen, Li and Wu, Penghao and Li, Hongyang and Yan, Junchi and Tao, Dacheng},
  booktitle = {European Conference on Computer Vision (ECCV)},
  year      = {2022}
}

@inproceedings{zheng2024genad,
  title     = {{GenAD}: Generative End-to-End Autonomous Driving},
  author    = {Zheng, Wenzhao and Song, Ruiqi and Guo, Xianda and Zhang, Chenming and Chen, Long},
  booktitle = {European Conference on Computer Vision (ECCV)},
  year      = {2024}
}
\bibliographystyle{icml2027}

\end{document}